\documentclass[letterpaper]{article} % DO NOT CHANGE THIS
\usepackage{aaai2027}  % DO NOT CHANGE THIS
\usepackage[hyphens]{url}  % DO NOT CHANGE THIS
\usepackage{graphicx} % DO NOT CHANGE THIS
\usepackage{natbib}  % DO NOT CHANGE THIS AND DO NOT ADD ANY OPTIONS TO IT
\usepackage{caption} % DO NOT CHANGE THIS AND DO NOT ADD ANY OPTIONS TO IT
\usepackage{algorithm}
\usepackage{algorithmic}

\usepackage{newfloat}
\usepackage{amsthm}

\newtheorem{proposition}{Proposition}[section]
\usepackage{dsfont}
\usepackage{amsfonts}
\usepackage{amssymb}
\usepackage{multirow}
\usepackage{amsmath}
\usepackage{microtype}
\usepackage{graphicx}
\usepackage{subcaption}
\usepackage{booktabs} % for professional tables
\usepackage{multirow} 
\usepackage{listings}
\usepackage{amsthm}
\usepackage{makecell}

\usepackage{tikz}

\DeclareCaptionStyle{ruled}{labelfont=normalfont,labelsep=colon,strut=off} % DO NOT CHANGE THIS
\floatstyle{ruled}
\newfloat{listing}{tb}{lst}{}
\floatname{listing}{Listing}

\usepackage{booktabs}

\usepackage[colorlinks,linkcolor=red,citecolor=blue,urlcolor=blue]{hyperref}
\RenewDocumentCommand{\eqref}{m}{%
  \hyperref[#1]{\textcolor{red}{\textup{(\ref*{#1})}}}}
\newcommand{\floatref}[1]{%
  \hyperref[#1]{\textcolor{red}{\ref*{#1}}}}
\newcommand{\emaillink}[2]{\href{mailto:#1}{\textcolor{black}{#2}}}
\newcommand{\kannanshortauthor}{%
  \hyperlink{cite.kannan2025strong}{\textcolor{blue}{Kannan et al.}}}
\newcommand{\citekannan}{(\kannanshortauthor~\citeyear{kannan2025strong})}
\newcommand{\citetkannan}{\kannanshortauthor~\citeyearpar{kannan2025strong}}

\title{LAP: Learning-Augmented Partitioning for Accelerating \\
Global Optimization of Nonconvex QCQPs}

\author{
    Dekang Meng\textsuperscript{\rm 1},
    Harsha Nagarajan\textsuperscript{\rm 2}\corresponding,
    Mathieu Tanneau\textsuperscript{\rm 1},
    Russell Bent\textsuperscript{\rm 2},
    Pascal Van Hentenryck\textsuperscript{\rm 1}\corresponding
}

\affiliations{
    \textsuperscript{\rm 1}H. Milton Stewart School of Industrial \& Systems Engineering,
    Georgia Institute of Technology\\
    \textsuperscript{\rm 2}Applied Mathematics \& Plasma Physics,
    Los Alamos National Laboratory\\
    \{\emaillink{dm649@gatech.edu}{dm649}, \emaillink{pvh@gatech.edu}{pvh}\}@gatech.edu,
    \{\emaillink{harsha@lanl.gov}{harsha}, \emaillink{rbent@lanl.gov}{rbent}\}@lanl.gov,
    \emaillink{mathieu.tanneau.2012@polytechnique.org}{mathieu.tanneau.2012@polytechnique.org}
}

\begin{document}

\maketitle

\begin{abstract}
Nonconvex quadratically constrained quadratic programs (QCQPs) arise throughout power systems, control, signal processing, and machine learning, yet remain expensive to solve globally because initial convex relaxations can be weak and branch-and-bound trees can be large. This work proposes Learning-Augmented Partitioning (LAP), a hierarchical framework that learns effective instance-specific variable-domain partitioning policies. LAP first predicts variable-importance scores that induce sparse refinement patterns and then uses a policy-conditioned surrogate to score candidate policies according to their predicted effect on the initial relaxation bound. At test time, LAP selects and applies one policy before downstream optimization begins, strengthening the initial relaxation while avoiding repeated solver evaluations. On generic bilinear and QCQP benchmarks with up to 50 variables and 262 quadratic terms, LAP reduces the root-node effective optimality gap by up to \(19.2\times\) and end-to-end runtime by up to \(3.38\times\) relative to the solver's default configuration. LAP is further evaluated on AC optimal power flow benchmark networks containing up to 1,813 variables and 2,234 distinct quadratic terms. On IEEE 118-bus instances, LAP reduces the optimality gap at the solver time limit from \(23.7\%\) to \(10.9\%\). These results demonstrate the effectiveness of learned partitioning for both generic and large, structured nonconvex optimization problems.
\end{abstract}

\section{Introduction}

Nonconvex quadratically constrained quadratic programs
(QCQPs) arise in power systems, control, signal processing,
and machine learning, yet remain challenging to solve to
certified global optimality. Global solvers rely on convex
relaxations to obtain lower bounds within branch-and-bound.
Weak initial relaxations can lead to extensive search,
making formulation strengthening before branching an
important component of global optimization. Many applications require the repeated solution of QCQPs
with similar underlying structure and varying model
parameters, such as power systems operating under changing
demand conditions. This creates an opportunity to exploit
shared problem structure through learning and amortize
the cost of training across subsequent optimization instances.

Variable-domain partitioning tightens relaxations of
nonconvex QCQPs by constructing piecewise convex envelopes
over smaller subdomains \cite{beach2024enhancements}.
Its effectiveness depends on the allocation of refinement
effort across variables. Dense partitioning increases
formulation size and computational cost, while targeted
refinement can strengthen relaxations with fewer partition
points. Partitioning therefore presents a resource-allocation
problem that balances relaxation strength against
formulation complexity.

Strong Partitioning formulates the selection of partition
locations as a bilevel optimization problem and develops
a learning-based approximation of the resulting policies
\cite{kannan2025strong}. Constructing expert policies for
supervision requires repeated optimization solves, resulting
in substantial offline computational costs. The original
formulation prescribes a fixed number of candidate partition
points per variable, with variable-specific refinement
identified as a direction for future work.
Incorporating variable-specific refinement into the bilevel
formulation introduces additional combinatorial decisions,
further motivating computationally efficient approaches
to partition construction.

This paper introduces \textbf{L}earning-\textbf{A}ugmented
\textbf{P}artitioning (LAP), a hierarchical learning framework
for constructing instance-specific sparse partitioning policies.
Since refinement benefits are coupled through quadratic
interactions, LAP uses variable-importance predictions to
guide candidate generation and policy-level evaluation
to assess their combined effects. A policy-conditioned graph neural
network predicts the initial relaxation bound of each
candidate, and a single policy is selected by balancing
predicted relaxation strength against partition-induced
formulation complexity. Both learning components obtain
supervision through initial relaxation evaluations.
At inference, LAP avoids candidate-specific partitioned
relaxation solves and initializes the downstream solver
while preserving its search procedures and optimality
guarantees.

Experiments on $50$-variable QCQPs suggest substantially
lower offline supervision costs for LAP compared with
the reported expert-policy generation costs of Strong
Partitioning.
LAP also strengthens initial relaxations and accelerates
global optimization on synthetic benchmarks using Alpine.jl,
with further evaluations demonstrating compatibility with
SCIP strong branching and effectiveness on structured
AC optimal power flow problems.

The main contributions are:
\begin{itemize}
    \item A hierarchical learning framework combining
    variable-importance prediction, sparse candidate
    generation, and policy-conditioned relaxation-bound
    prediction for instance-specific partitioning.

    \item A computationally efficient, complexity-aware
    policy-selection mechanism that requires only initial
    relaxation evaluations for supervision and preserves
    downstream solver guarantees.

    \item Empirical evidence of reduced supervision costs,
    stronger initial relaxations, and accelerated global
    optimization on synthetic QCQPs, together with
    compatibility with strong branching and applicability
    to large-scale AC optimal power flow.
\end{itemize}

\section{Related Work}
\label{sec:related}

\paragraph{Partitioning-based convexification.}
McCormick envelopes and their piecewise extensions provide
the foundation for partitioning-based relaxations of
nonconvex quadratic programs
\cite{mccormick1976computability,misener2012global}.
Dynamic multivariate partitioning selectively refines
variable domains during global optimization
\cite{alpine_CP2016,nagarajan2019adaptive}, while subsequent
work develops enhanced discretization formulations
\cite{beach2024enhancements,beach2024enhancements_part2}.
Strong Partitioning optimizes breakpoint locations through
a bilevel formulation and learns approximations of the
resulting expert policies \citekannan{}.
LAP extends this line of work through variable-specific
refinement densities, relaxation-based supervision, and
complexity-aware selection over a finite candidate pool.

\paragraph{Learning-guided optimization.}
Learning has been applied to numerous decisions within
exact optimization algorithms
\cite{bengio2021methodological,huchette2023deep}.
Learned branching approximates expensive strong-branching
decisions using solver observations and structured problem
representations
\cite{achterberg2005branching,khalil2016learning,gasse2019exact}.
Related approaches learn to schedule primal heuristics
\cite{chmiela2021learning} and select cutting planes
\cite{baltean2019scoring,paulus2022learning,wang2023learning}.
NeuralCut learns from look-ahead bound improvements
\cite{paulus2022learning}, while hierarchical cut selection
jointly learns the number and ordering of selected cuts
\cite{wang2023learning}.
Graph convolutional networks can also learn when to skip
costly probing in MINLP solvers
\cite{zhang2025probing}.
LAP addresses the complementary problem of constructing
sparse initial partitions for nonconvex QCQPs, where
policy quality depends jointly on refinement allocation,
breakpoint locations, and formulation complexity.

\paragraph{Structured quadratic optimization.}
Specialized branching methods for nonconvex quadratic
optimization exploit problem structure and relaxation
information
\cite{dey2019new,dey2026extreme,gonzalez2025learning}.
Graph-based representations of quadratic programs include
tripartite graphs, hypergraphs, and architectures designed
to capture quadratic interactions
\cite{wu2024representing,xiong2024neuralqp,chen2024expressive}.
LAP adopts a policy-conditioned tripartite representation
to predict the relaxation bound induced by an
instance--policy pair before downstream optimization.

\paragraph{AC optimal power flow.}
Tight convex relaxations are central to global ACOPF.
Prior work develops quadratic and piecewise convex relaxations
\cite{coffrin2016qc,lu2018tight} and strengthens them through
bound tightening \cite{sundar2023optimization}, including
learning-guided variable selection \cite{cengil2025learning}.
Historical data can also restrict voltage bounds for spatial branching
\cite{repiso2025databoosted}. In contrast, LAP learns sparse initial
partitions to strengthen relaxations of nonconvex ACOPF QCQPs.
\section{Problem Formulation}
\label{sec:problem}

\subsection{Nonconvex QCQPs}
\label{sec:qcqp}

This work considers nonconvex quadratically constrained quadratic
programs (QCQPs) of the form
\begin{equation}
\label{eq:qcqp}
\begin{aligned}
\min_{x\in[\ell,u],\,W=xx^\top}
\quad
& r_0^\top x+\langle Q_0,W\rangle,\\
\text{s.t.}\quad
& r_k^\top x+\langle Q_k,W\rangle\leqslant b_k,
\qquad k=1,\ldots,m.
\end{aligned}
\end{equation}
Here, $Q_k\in\mathbb{R}^{n\times n}$ are symmetric matrices
and $r_k\in\mathbb{R}^n$ for $k=0,\ldots,m$.
An instance is specified by
\[
I=
\bigl(
Q_0,r_0,\{Q_k,r_k,b_k\}_{k=1}^{m},\ell,u
\bigr).
\]
Linear constraints correspond to $Q_k=0$, and equality
constraints can be represented by pairs of inequalities.
The lifted relation $W=xx^\top$, with $W_{ij}=x_i\cdot x_j$,
captures the nonconvex quadratic structure. The variables are assumed to have
finite bounds. Fixed variables can be eliminated and the
remaining variables affinely scaled to $x\in[0,1]^n$,
with the same notation retained for the transformed instance
and the additive objective constant omitted.

\subsection{Sparse Partitioned Relaxations}
\label{sec:pmr}

The McCormick envelope gives the convex-hull relaxation of a
bilinear term over a box, with an analogous convex-hull
envelope for a univariate quadratic term over a bounded interval.
Variable-domain partitioning strengthens
these relaxations by constructing piecewise convex envelopes
over smaller subdomains. This work adopts the partitioned
relaxation formulation of \citetkannan{}.

Let $d\geqslant 1$ denote the maximum number of interior
partition points per variable. Their locations are represented by
\[
P\in\mathbb{R}^{n\times(d+2)},
\quad
0=P_{i1}\leqslant\cdots\leqslant P_{i,d+1}
\leqslant P_{i,d+2}=1,
\]
together with a binary activation mask
\[
Z\in\{0,1\}^{n\times d}.
\]
An entry $Z_{ij}=1$ indicates that the point $P_{i,j+1}$
is active. Active points are distinct and lie strictly
within $(0,1)$. Inactive entries do not contribute to
the partition. The effective number of interior points
for variable $x_i$ is therefore
\[
K_i=\sum_{j=1}^{d}Z_{ij}.
\]
A partitioning policy is denoted by
\[
\pi=(Z,P),
\qquad
\|\pi\|_0=\|Z\|_0=\sum_{i=1}^{n}K_i,
\]
where $\|\pi\|_0$ measures the total number of active
interior points.

The active points divide the domain of each variable into
$K_i+1$ subintervals (partitions). Let
$\mathcal{F}_{\mathrm{root}}(I;\pi)$ denote the resulting
mixed-integer partitioned relaxation, including the associated auxiliary
variables and partition-selection constraints. Its initial
relaxation bound is
\begin{equation}
\label{eq:vroot}
v_{\mathrm{root}}(I;\pi)
=
\min_{(x,W,\eta)\in\mathcal{F}_{\mathrm{root}}(I;\pi)}
\left(
r_0^\top x+\langle Q_0,W\rangle
\right),
\end{equation}
where $\eta$ collects auxiliary variables. Every feasible point
of \eqref{eq:qcqp} lifts to a feasible point of this relaxation,
so $v_{\mathrm{root}}(I;\pi)$ lower-bounds the QCQP optimum.
Supervision uses the certified lower bound returned by the solver.
The subscript $\mathrm{root}$ denotes the initial
relaxation before branching and refinement.

\subsection{Sparse Policy-Selection Objective}
\label{sec:sp-target}

Finer partitions can strengthen the initial relaxation
at the expense of increased formulation complexity.
Let $\Pi_d(I)$ denote the set of valid partitioning policies
with at most $d$ interior points per variable, and let
$c(I;\pi)\geqslant 0$ measure the complexity induced by
policy $\pi$. The target policy solves
\begin{equation}
\label{eq:sparse-policy-objective}
\max_{\pi\in\Pi_d(I)}
\quad
v_{\mathrm{root}}(I;\pi)
-
\lambda\cdot c(I;\pi),
\end{equation}
where $\lambda\geqslant 0$ controls the tradeoff between
relaxation strength and formulation complexity.

LAP instantiates $c(I;\pi)$ using the interaction-aware
complexity measure
\[
c_{\mathrm{LAP}}(I;\pi)
=
\sum_{i=1}^{n}K_i
+
\sum_{\{i,j\}\in E_Q(I)}
(K_i+1)(K_j+1),
\]
where $E_Q(I)$ denotes the set of distinct off-diagonal
quadratic interactions in the objective and constraints.
The first term counts active interior points, while the
second counts potential pairs of subintervals associated
with bilinear terms. Adding one interior point to variable
$x_i$ increases this complexity by
\[
\Delta c_i
=
1+\sum_{j\in\mathcal{N}_Q(i)}(K_j+1),
\]
where $\mathcal{N}_Q(i)$ denotes the set of variables
connected to $x_i$ through interactions in $E_Q(I)$.
This measure provides an interaction-aware proxy for
partition-induced formulation growth.

\begin{figure*}[t]
    \centering
    \includegraphics[width=\linewidth]
    {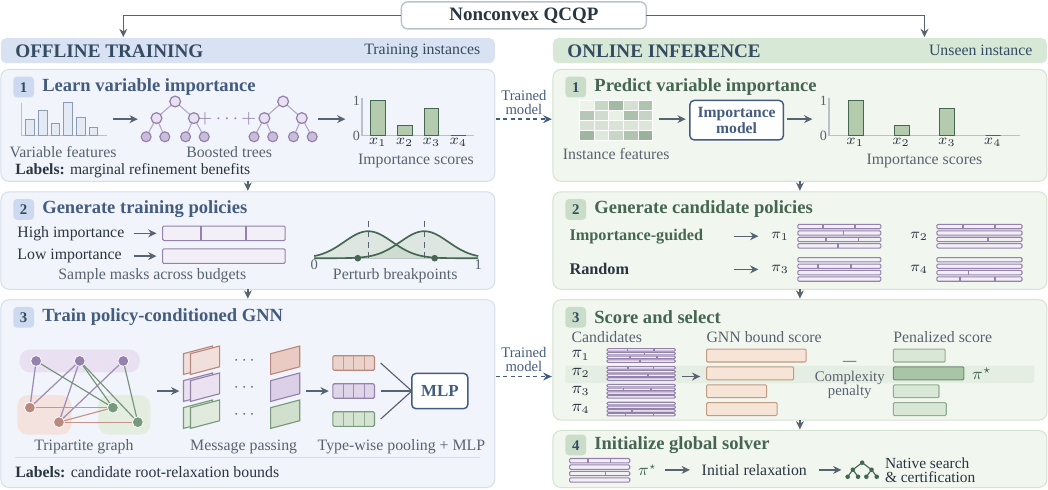}
    \caption{Overview of the LAP framework.}
    \label{fig:lap-pipeline}
\end{figure*}
\section{Learning-Augmented Partitioning}
\label{sec:framework}

Directly solving Formulation~\eqref{eq:sparse-policy-objective} is
computationally expensive: the activation pattern is combinatorial,
the partition locations are continuous, and evaluating a policy
requires solving its associated relaxation. LAP approximates
this objective by constructing a finite candidate set and learning to
score its policies before applying one selected policy to the
downstream optimization procedure.

A variable-importance model first identifies variables that are likely to
benefit from refinement. These predictions guide the construction of sparse
candidate policies, which are then evaluated by a policy-conditioned
surrogate. The surrogate predicts a normalized root-bound score for each
candidate, allowing the policies to be ranked without solving their
candidate-specific partitioned relaxations. Only the selected policy is
applied to the downstream optimization procedure.

The framework consists of four stages:
\textit{(i)} variable-importance estimation,
\textit{(ii)} importance-guided candidate generation,
\textit{(iii)} policy-conditioned root-bound prediction, and
\textit{(iv)} final policy selection and downstream execution.
An overview is shown in Figure~\floatref{fig:lap-pipeline}.

\subsection{Framework and Single-Level Policy Selection}
\label{sec:single-level}
\label{sec:framework-decomp}

Given an instance $I$, LAP constructs an evaluation pool
\[
\mathcal{C}_{\mathrm{eval}}(I)
=
\mathcal{C}_{\mathrm{guided}}(I)
\cup
\mathcal{C}_{\mathrm{rand}}(I),
\]
consisting of importance-guided and randomly generated
candidate policies, respectively.

The surrogate is trained on within-instance min--max normalized
relaxation bounds. Let $\mathcal{C}_{\mathrm{train}}(I)$ denote
the 20 training candidates generated for instance $I$. Define
\[
\bar{v}_{\mathrm{root}}(I;\pi)
=
\frac{v_{\mathrm{root}}(I;\pi)-v_{\min}}
     {v_{\max}-v_{\min}},
\]
where $v_{\min}$ and $v_{\max}$ are the minimum and maximum
root-relaxation bounds over $\mathcal{C}_{\mathrm{train}}(I)$,
respectively. At inference, the surrogate directly predicts
$\widehat{\bar{v}}_{\mathrm{root}}(I;\pi)$.
The complexity measure is similarly normalized as
\[
\bar{c}_{\mathrm{LAP}}(I;\pi)
=
\frac{c_{\mathrm{LAP}}(I;\pi)-c_{\min}}
     {c_{\max}-c_{\min}},
\]
where $c_{\min}$ and $c_{\max}$ are the minimum and maximum
complexities over $\mathcal{C}_{\mathrm{eval}}(I)$,
respectively. For either normalization, all normalized values
are set to zero when the corresponding range is zero.
The selected policy is
\begin{equation}
\label{eq:single-level}
\pi^\star
=
\arg\max_{\pi\in\mathcal{C}_{\mathrm{eval}}(I)}
\left[
\widehat{\bar v}_{\mathrm{root}}(I;\pi)
-
\lambda_{\mathrm{LAP}}\cdot
\bar c_{\mathrm{LAP}}(I;\pi)
\right],
\end{equation}
where $\lambda_{\mathrm{LAP}}\geq 0$ controls the tradeoff
between predicted relaxation strength and formulation
complexity. The experimental configuration sets
$\lambda_{\mathrm{LAP}}=0.2$.

Formulation~\eqref{eq:single-level} provides a single-level
surrogate for the policy-selection problem in
Formulation~\eqref{eq:sparse-policy-objective}.
Its effectiveness depends on candidate coverage and
surrogate accuracy.

\subsection{Scalable Variable-Importance Estimation}
\label{sec:policy-construction}
\label{sec:importance-role}
\label{sec:importance-prediction}

The benefit of partitioning varies across variables.
LAP assigns each variable $x_i$ an instance-relative
importance score $\rho_i\in[0,1]$ to guide the allocation
of partition points.

\paragraph{Variable representation.}
Each variable is represented by a fixed-dimensional feature
vector $\phi_i(I)\in\mathbb{R}^{p_{\mathrm{feat}}}$ computed
from the instance coefficients, including linear and quadratic
coefficient magnitudes, interaction degrees, and local
structural and spectral quantities. Since $p_{\mathrm{feat}}$
is independent of problem dimension, the importance predictor
can be transferred across instance sizes.
The variable-level feature definitions are provided in
Appendix~\ref{app:importance-features}.

A shared histogram-based gradient-boosting regressor
predicts $s_i=\psi_1(\phi_i(I);\theta_{\mathrm{imp}})$.
The importance scores are obtained through within-instance
normalization:
\[
\rho_i=
\frac{s_i-\min_j s_j}
{\max_j s_j-\min_j s_j+\varepsilon_{\mathrm{norm}}},
\]
where $\varepsilon_{\mathrm{norm}}>0$ prevents numerical degeneracy.

\paragraph{Importance supervision.}
\label{sec:importance-labels}

Importance labels measure the marginal contribution of
refining each variable under two complementary reference
policies. Let $P^{\mathrm{uni}}$ denote the uniform partition
with interior points $P^{\mathrm{uni}}_{i,j+1}=j/(d+1)$,
$j=1,\ldots,d$, and let $Z^{\mathbf{0}}$ and $Z^{\mathbf{1}}$
denote the all-zero and all-one masks, respectively.
Let $Z^{\mathbf{0},+i}$ activate all interior points of
variable $x_i$ in $Z^{\mathbf{0}}$, and
$Z^{\mathbf{1},-i}$ deactivate all interior points of
$x_i$ in $Z^{\mathbf{1}}$.
Writing $v_{\mathrm{uni}}(Z)=v_{\mathrm{root}}(I;(Z,P^{\mathrm{uni}}))$,
the marginal contributions are
\[
\begin{aligned}
\Delta_i^{+}
&=v_{\mathrm{uni}}(Z^{\mathbf{0},+i})
-v_{\mathrm{uni}}(Z^{\mathbf{0}}),\\
\Delta_i^{-}
&=v_{\mathrm{uni}}(Z^{\mathbf{1}})
-v_{\mathrm{uni}}(Z^{\mathbf{1},-i}).
\end{aligned}
\]
These quantities measure the contribution of refining
$x_i$ under sparse and dense refinement, respectively.
After separately normalizing both marginal vectors
within the instance, the importance label is
\[
y_i^{\mathrm{imp}}=
\frac{1}{2}\left(\widetilde{\Delta}_i^{+}
+\widetilde{\Delta}_i^{-}\right).
\]
Constructing these labels requires $2(n+1)$ initial
relaxation evaluations per training instance.

\paragraph{Training objective.}
Given training instances $\{I_g\}_{g=1}^{G}$ with
variable-level labels $\{y_{g,i}^{\mathrm{imp}}\}_{i=1}^{n_g}$,
write $s_{g,i}=\psi_1(\phi_i(I_g);\theta_{\mathrm{imp}})$.
The importance predictor minimizes
\begin{equation}
\label{eq:importance-training}
\theta_{\mathrm{imp}}^\star
=
\arg\min_{\theta_{\mathrm{imp}}}
\sum_{g=1}^{G}\frac{1}{n_g}
\sum_{i=1}^{n_g}
\left(s_{g,i}-y_{g,i}^{\mathrm{imp}}\right)^2.
\end{equation}

\subsection{Importance-Guided Candidate Generation}
\label{sec:guided-policy-gen}

Given the predicted importance vector
$\rho=(\rho_1,\ldots,\rho_n)$, LAP generates candidate
policies by determining how many partition points to
allocate to each variable and where to place them.

\paragraph{Refinement allocation.}
Let $\mathcal{B}=\{B_1,\ldots,B_L\}$ denote a collection
of target budgets for the expected number of proposed
interior points. For each budget $B\in\mathcal{B}$,
the importance scores are mapped to activation probabilities
\[
p_i^{(B)}=\operatorname{clip}\bigl(
\operatorname{sigmoid}(a(\rho_i-b_B)),\,
\varepsilon_{\mathrm{clip}},\,1-\varepsilon_{\mathrm{clip}}\bigr),
\]
where $a>0$ controls sensitivity to importance,
$0<\varepsilon_{\mathrm{clip}}<1/2$, and $b_B$ is calibrated
such that
\[
\sum_{i=1}^{n}d\cdot p_i^{(B)}\approx B.
\]

To generate diverse refinement patterns, LAP combines
two sampling modes. With probability $\omega$, variable
$x_i$ receives all $d$ partition points with probability
$p_i^{(B)}$ and zero points otherwise.
With probability $1-\omega$, a latent activation
probability $\zeta_i$ is sampled according to
\[
\zeta_i\sim\operatorname{Beta}
\left(\nu\cdot p_i^{(B)},\nu(1-p_i^{(B)})\right),
\]
followed by a proposed partition count
$K_i^{\mathrm{prop}}\sim\operatorname{Binomial}(d,\zeta_i)$.
Here, $\omega\in[0,1]$ controls the mixture of the two
sampling modes, while $\nu>0$ controls the dispersion
of refinement counts.

Both modes preserve the expected refinement allocation:
\[
\mathbb{E}[K_i^{\mathrm{prop}}\mid\rho,B]=d\cdot p_i^{(B)}.
\]
Thus, the expected number of proposed points is
nondecreasing with variable importance, while the
mixture allows both concentrated and intermediate
refinement patterns. Additional distributional properties
of the sampling procedure are derived in
Appendix~\ref{app:sampling-proof}.

\paragraph{Breakpoint placement.}
Given $K_i^{\mathrm{prop}}$, a subset
$\mathcal{J}_i\subseteq\{1,\ldots,d\}$ of that cardinality
is sampled uniformly without replacement.
The selected uniform breakpoints are perturbed by
independent Gaussian noise $\xi_{ij}\sim\mathcal{N}(0,\sigma^2)$:
\[
P_{i,j+1}^{\mathrm{prop}}=
\operatorname{clip}(P_{i,j+1}^{\mathrm{uni}}+\xi_{ij},0,1),
\qquad j\in\mathcal{J}_i.
\]
Boundary points and duplicate coordinates are removed,
and the remaining interior points are sorted to construct
the effective policy $(Z,P)$ and counts $K_i$.
The resulting partition is used consistently for graph
construction, complexity evaluation, and solver initialization.

The resulting policies form $\mathcal{C}_{\mathrm{guided}}(I)$.
Random policies generated over the same budget levels
without importance guidance provide additional coverage
of alternative refinement patterns. The complete
candidate-generation algorithm is provided in
Appendix~\ref{app:policy-generation}.

\subsection{Policy-Conditioned Root-Bound Prediction}
\label{sec:lb-predictor}
\label{sec:lb-objective}

The second learning component predicts the normalized
root-relaxation bound induced by a candidate policy.
Training labels are obtained from initial partitioned-relaxation
solves. At inference, the surrogate evaluates candidate policies
without requiring additional candidate-specific relaxation solves.

\paragraph{Tripartite graph representation.}
\label{sec:tripartite-graph}

\begin{figure}[t]
    \centering
    \includegraphics[width=\linewidth]
    {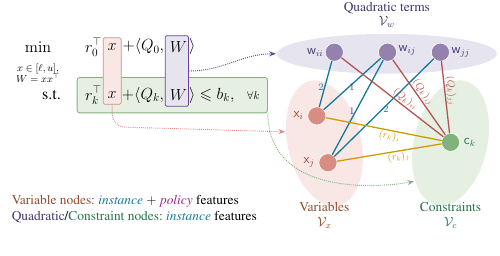}
    \caption{Policy-conditioned tripartite graph.}
    \label{fig:tripartite}
\end{figure}

Each instance--policy pair is represented by a tripartite graph
\[
\mathcal{G}(I;\pi)=
\left(\mathcal{V}_x\cup\mathcal{V}_w\cup\mathcal{V}_c,
\mathcal{E}\right),
\]
where $\mathcal{V}_x$ contains variable nodes $\mathsf{x}_i$,
$\mathcal{V}_w$ contains quadratic-term nodes $\mathsf{w}_{ij}$
for distinct monomials $x_i\cdot x_j$, and $\mathcal{V}_c$ contains
objective and constraint nodes $\mathsf{c}_k$, with $k=0$
denoting the objective.
Edges encode algebraic participation relationships
among the three node types, as illustrated in
Figure~\floatref{fig:tripartite}.

\paragraph{Node and edge features.}
\label{sec:lb-features}

The graph combines instance-level features with
candidate-specific partitioning decisions. Variable nodes
include presolve and unpartitioned McCormick relaxation
values, together with the effective partition count $K_i$,
point coordinates, and activation mask.
Quadratic-term nodes include information on the corresponding
lifted variables and their relaxation values.
Objective and constraint nodes incorporate spectral
descriptors, coefficient similarities, and presolve
and McCormick activity information.

Variable--constraint edges encode linear coefficients
$(r_k)_i$, quadratic--constraint edges encode quadratic
matrix entries $(Q_k)_{ij}$, and variable--quadratic edges
encode participation in quadratic terms.
The objective is represented through the same edge
relations using $k=0$. Instance-level features are computed
once and shared across candidate policies, while partition
features are attached to the corresponding variable nodes.
Detailed node and edge feature definitions are provided in
Appendix~\ref{app:gnn-features}.

\paragraph{Typed message passing and readout.}
\label{sec:lb-gnn}

The surrogate performs $T$ rounds of typed message passing.
At each update, a node aggregates messages separately
over its neighboring relation types:
\begin{equation}
\label{eq:tripartite_mp}
h_i^{+}=
F_{\tau(i)}
\left(h_i,
\left\{\sum_{j\in\mathcal{N}_r(i)}
\mu_r(h_j,e_{ji})\right\}_{r}\right),
\end{equation}
where $\tau(i)\in\{x,w,c\}$ denotes the node type,
$r$ indexes relation types, $\mathcal{N}_r(i)$ denotes
the corresponding neighborhood of node $i$, and
$e_{ji}$ is the associated edge feature. The sequential message-passing
updates are specified in Appendix~\ref{app:gnn-message-passing}.

After $T$ rounds, node embeddings are mean-pooled
separately by type:
\begin{equation}
\label{eq:type_pool}
\bar h_\tau=
\frac{1}{|\mathcal{V}_\tau|}
\sum_{i\in\mathcal{V}_\tau}h_i^{(T)},
\qquad \tau\in\{x,w,c\}.
\end{equation}
The predicted normalized relaxation bound is
\[
\widehat{\bar v}_{\mathrm{root}}(I;\pi)
=\, \psi_{\mathrm{LB}}(\mathcal{G}(I;\pi))
=\, \operatorname{MLP}([\bar h_x,\bar h_w,\bar h_c]).
\]
Shared message functions and sum aggregation yield
permutation-equivariant node embeddings, while type-wise
pooling yields a permutation-invariant graph representation
under consistent relabeling of the encoded graph.
A proof of this property is provided in
Appendix~\ref{app:permutation-proof}.

\paragraph{Training objective.}
\label{sec:lb-loss}

For training instance $I_g$ and candidate policy
$\pi_{g,j}$, let
\[
\begin{aligned}
y_{g,j}^{\mathrm{LB}}
&=\bar v_{\mathrm{root}}(I_g;\pi_{g,j}),\\
\widehat y_{g,j}^{\mathrm{LB}}
&=\psi_{\mathrm{LB}}(\mathcal{G}(I_g;\pi_{g,j})).
\end{aligned}
\]
The surrogate is trained using a weighted regression
loss combined with a pairwise ranking loss:
\[
\begin{aligned}
\mathcal{L}_{\mathrm{LB}}
&=\sum_{g,j}\chi_{g,j}\cdot
\ell_\delta(\widehat y_{g,j}^{\mathrm{LB}},y_{g,j}^{\mathrm{LB}})\\
&\quad+\lambda_{\mathrm{rank}}
\sum_g\sum_{(j,j')\in\mathcal{R}_g}
\left[\gamma-(\widehat y_{g,j}^{\mathrm{LB}}
-\widehat y_{g,j'}^{\mathrm{LB}})\right]_+,
\end{aligned}
\]
where $\ell_\delta$ denotes the Huber loss,
$\lambda_{\mathrm{rank}}\geqslant0$ controls the ranking
penalty, $\gamma>0$ is the ranking margin, and
$[z]_+=\max\{0,z\}$. The within-instance ranking pairs are
\[
\mathcal{R}_g=
\{(j,j'):y_{g,j}^{\mathrm{LB}}>y_{g,j'}^{\mathrm{LB}}\}.
\]
The regression weights $\chi_{g,j}$ increase with the
within-instance percentile of the true relaxation bound,
emphasizing stronger candidate policies.
The ranking loss encourages correct within-instance
ordering of candidate relaxation bounds.
\subsection{Policy Selection and Downstream Execution}
\label{sec:policy-selection}

At inference, instance-level features are computed once
and shared across candidate policies. The tripartite
surrogate predicts normalized relaxation bounds for the
generated policies, and their effective partition complexities
are evaluated analytically. A single policy is selected
according to Formulation~\eqref{eq:single-level}.

The quality of policy selection depends on candidate coverage
and surrogate accuracy. For the following analysis,
$\bar v_{\mathrm{root}}(I;\pi)$ denotes the true relaxation
bound min--max normalized over $\mathcal C_{\mathrm{eval}}(I)$
using the same normalization convention as the training labels.
Let
\[
J_I(\pi)=\bar v_{\mathrm{root}}(I;\pi)
-\lambda_{\mathrm{LAP}}\cdot\bar c_{\mathrm{LAP}}(I;\pi)
\]
denote the true penalized score, and let $\widehat J_I(\pi)$
denote its predicted counterpart in
Formulation~\eqref{eq:single-level}. Define the maximum
within-pool prediction error as
\[
\epsilon_{\mathcal C}
=
\max_{\pi\in\mathcal C_{\mathrm{eval}}(I)}
\left|\widehat J_I(\pi)-J_I(\pi)\right|.
\]
The selected policy satisfies
\[
J_I(\pi^\star)
\geqslant
\max_{\pi\in\mathcal C_{\mathrm{eval}}(I)}
J_I(\pi)-2\cdot\epsilon_{\mathcal C}.
\]
This follows from the optimality of $\pi^\star$ under
the predicted score and the error bound applied to both
the selected policy and the best candidate.
Appendix~\ref{app:selection-proof} provides the full proof
of this selection guarantee.

The selected policy initializes a valid partitioned
relaxation covering the original feasible set.
Predicted scores are used exclusively for policy selection.
All subsequent bounding, branching, refinement, and
optimality certification follow the downstream solver's
procedures, preserving its global-optimality guarantees.
\section{Experiments}
\label{sec:experiments}

The experiments evaluate three aspects of LAP: its ability to strengthen
initial partitioned MIP relaxations and accelerate certified global optimization
on controlled QCQP benchmarks, its compatibility with a distinct downstream branching
strategy, and its applicability to structured AC optimal power flow models.

\subsection{Experimental Setup}
\label{sec:exp_setup}

The main controlled evaluation uses the synthetic benchmarks
introduced for Strong Partitioning \citekannan{}:
bilinear QCQPs and general QCQPs with univariate quadratic
constraints. SP-ML2 denotes that study's learning-based approximation
of Strong Partitioning with two interior partition points per
partitioned variable. Each problem family contains $1{,}000$
instances per dimension, with the main evaluation focusing on
$n=50$ decision variables. Within each problem family and dimension, instances share
the quadratic interaction structure while varying in their
problem coefficients. The learning components are evaluated
through ten-fold cross-validation. The variable-importance
predictor is trained on $n=20$ instances and transferred to
$n=50$ instances, while the policy-conditioned bound predictor
is trained separately for each problem dimension.

Alpine.jl serves as the main global-optimization solver
for assessing the effect of initial partitioning. The comparison
includes Alpine's default adaptive partitioning, SP-ML2, and
LAP-GNN2, which uses the tripartite policy scorer with
at most $d=2$ interior partition points per variable.

For the synthetic benchmarks, relaxation quality is measured
by Alpine's first-iteration effective optimality gap, floored
at the target optimality gap of $10^{-4}$. Runtime is aggregated using the shifted
geometric mean with a shift of $10$ seconds.

A time limit of $7{,}200$ seconds is imposed on the downstream
Alpine solver, with timed-out runs recorded at the limit.
End-to-end runtimes
include online partition-policy construction and
initialization costs before aggregation. Configuration details can be found in Appendix~\ref{app:alpine}. Additional benchmark specifications and formal definitions
of the evaluation metrics are in
Appendix~\ref{app:benchmarks}.
\subsection{Controlled Evaluation with Alpine}
\label{sec:alpine_results}

\begin{table}[t]
\centering
\small
\setlength{\tabcolsep}{4pt}
\begin{tabular}{llrrr}
\toprule
Family & Method
& $\mathrm{Gap}_{\mathrm{root}}$
& Solver (s) & TLE \\
\midrule
\multirow{3}{*}{Bilinear}
& Alpine default    & 147 & 433.9 & 23 \\
& Alpine + SP-ML2   & 9.5 & 135.0 & 4 \\
& Alpine + LAP-GNN2 & \textbf{8.7}
                    & \textbf{124.5} & 4 \\
\midrule
\multirow{3}{*}{QCQP}
& Alpine default    & 80.8 & 294.9 & 3 \\
& Alpine + SP-ML2   & 4.8  & 123.1 & 1 \\
& Alpine + LAP-GNN2 & \textbf{4.2}
                    & \textbf{109.5} & 0 \\
\bottomrule
\end{tabular}

\caption{Alpine.jl results on $1{,}000$ out-of-fold instances
per family with $n=50$ decision variables.
$\mathrm{Gap}_{\mathrm{root}}$ denotes the geometric mean
of the first-iteration effective optimality gap, scaled by
$10^4$. Solver time denotes the shifted geometric mean
of downstream solver runtimes over all instances, with
timed-out runs recorded at $7{,}200$ seconds.
TLE denotes the number of instances that do not reach the
target optimality gap within the solver time limit.}
\label{tab:alpine_main}
\end{table}

\begin{figure}[t]
    \centering
    \includegraphics[width=0.98\linewidth]{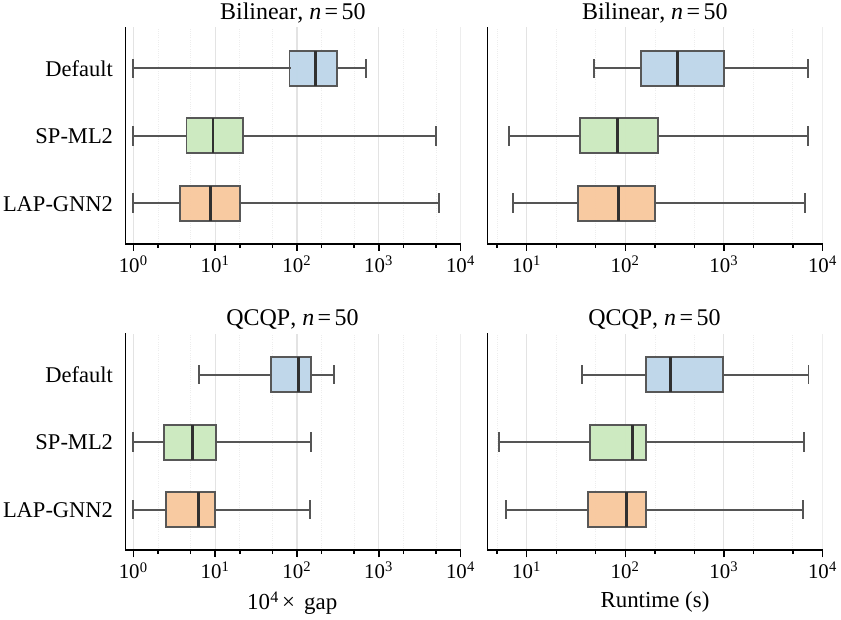}
    \caption{Distributions of the scaled first-iteration
    effective optimality gap (left) and downstream solver
    runtime (right) for $n=50$. Boxes indicate interquartile
    ranges, center lines indicate medians, and whiskers
    indicate minimum and maximum values. Both horizontal
    axes use logarithmic scales.}
    \label{fig:runtime}
\end{figure}

\paragraph{Relaxation quality and runtime.}
Relative to default Alpine, LAP
reduces the scaled initial gap from $147$ to $8.7$ on
bilinear instances and from $80.8$ to $4.2$ on general
QCQPs, corresponding to reductions of $16.9\times$
and $19.2\times$, respectively (Table~\floatref{tab:alpine_main}). LAP also achieves smaller
initial gaps and lower solver runtimes than SP-ML2 on
both problem families. Figure~\floatref{fig:runtime} illustrates
the corresponding distributions of relaxation quality
and solver runtime.

Including all online policy-selection overhead, LAP achieves
end-to-end runtimes of $128.2$ and $115.3$ seconds (shifted GM)
on bilinear and general QCQP instances, respectively,
corresponding to speedups of $3.38\times$ and $2.56\times$
over default Alpine.

\paragraph{Offline supervision efficiency.}
Variable-importance supervision requires
$2(n+1)$ relaxation solves per training instance, amounting
to $42$ evaluations for $n=20$, with shifted geometric
mean labeling times of $11.95$ and $7.91$ seconds for
bilinear and general QCQP instances, respectively.
Policy-scorer supervision requires $20$ relaxation evaluations
per training instance. For $n=50$ QCQPs, LAP's per-instance
candidate-labeling time is $313$ seconds (shifted GM),
compared with the reported $16{,}964$ seconds for
expert-policy generation used in SP-ML2.
These cross-study timings suggest substantially lower
supervision costs for LAP, subject to differences in
computational environments. Further statistics on
offline supervision costs and online runtimes are
provided in Appendix~\ref{app:computational-costs}.
\paragraph{Importance guidance ablation.}
The random-importance variant uses independent
$\mathcal{U}(0,1)$ scores during training and inference,
with the scorer retrained and all other settings fixed.
On a common subset
of $100$ randomly selected $n=50$ QCQP instances with
$d=2$, random importance guidance increases the shifted
geometric mean solver runtime from $98.2$ to $162.3$
seconds, a $1.65\times$ increase. This result supports
the hierarchical design, in which variable-level importance
predictions guide candidate construction before policy-level
evaluation.

\paragraph{Feature ablation.}
On $n=20$ bilinear instances, removing presolve, McCormick,
or spectral features reduces online overhead
by $1.2$, $1.9$, and $0.8$ seconds, respectively, while
increasing downstream solver runtime by $2.4$, $3.7$,
and $4.1$ seconds. 
\subsection{Compatibility with Strong Branching}
\label{sec:scip}

LAP is further evaluated with SCIP \cite{bestuzheva2025scip}
to assess its compatibility with different downstream
branching strategies. Both configurations use the same
controlled LP-probe strong-branching procedure, with presolve,
cut separation, and most primal heuristics disabled.
SCIP + LAP additionally initializes the formulation
using LAP-selected partitions. The detailed SCIP configuration is provided in
Appendix~\ref{app:scip}.

As shown in Table~\floatref{tab:scip}, LAP reduces solver runtime
by factors of $1.72$ and $1.26$ on bilinear and general
QCQP instances, respectively. The corresponding timeout
rates decrease from $55\%$ to $10\%$ and from $61\%$ to zero.
The geometric mean of node counts observed at termination
decreases by factors of $4.41$ and $4.37$, respectively.
These results demonstrate that learned initial partitioning
complements strong branching.

\begin{table}[t]
\centering
\small
\begin{tabular}{llrrr}
\toprule
Dataset & Method & Nodes & Solver (s) & TLE \\
\midrule
Bilinear & SCIP       & 172,777 & 1,546.8 & 55 \\
         & SCIP + LAP &  39,216 &   898.7 & 10 \\
QCQP     & SCIP       & 119,142 & 1,548.7 & 61 \\
         & SCIP + LAP &  27,279 & 1,233.4 &  0 \\
\bottomrule
\end{tabular}
\caption{SCIP strong-branching performance on $100$ randomly
selected $n=50$ instances per problem family. Nodes denotes
the geometric mean of node counts at termination, including
incomplete searches. Solver runtime is reported as the
shifted geometric mean over all instances, excluding LAP's
online preprocessing cost, with timed-out runs recorded at
$7{,}200$ seconds. TLE denotes the number of timed-out instances.}
\label{tab:scip}
\end{table}

\subsection{Application to AC Optimal Power Flow}
\label{sec:acopf}

LAP is further evaluated on the IEEE 30- and 118-bus
AC optimal power flow (ACOPF) networks
\cite{babaeinejadsarookolaee2019pglib}. The mathematical
formulation and experimental protocol are detailed in
Appendix~\ref{app:acopf}.
The formulation uses rectangular voltage coordinates
$\mathrm{Volt}_i=e_i+\mathrm{i}\cdot f_i$ \cite{molzahn2019survey}
and introduces auxiliary variables to obtain an exact nonconvex
QCQP reformulation of ACOPF.
The IEEE 118-bus formulation contains $1{,}813$ decision
variables and $2{,}636$ constraints excluding variable bounds,
of which $1{,}806$ are quadratic, with $2{,}234$ distinct
quadratic monomials across the constraints.
The evaluation uses $100$ held-out operating-condition snapshots
per network generated with PGLearn \cite{klamkin2025pglearn},
with a downstream Alpine time limit of $3{,}600$ seconds.
Residual optimality gaps are evaluated at solver termination
across all test snapshots using definition in Appendix~\ref{app:evaluation-metrics}.

Relative to default Alpine, LAP reduces the median
residual optimality gap from $2.6\%$
to $0.22\%$ on the IEEE 30-bus network and from $23.7\%$
to $10.9\%$ on the IEEE 118-bus network.
These results demonstrate the effectiveness of learned
initial partitioning for global optimization of large,
structured nonconvex QCQPs under a fixed budget.
\section{Conclusion}
\label{sec:conclusion}

This work introduced Learning-Augmented Partitioning (LAP),
a hierarchical learning framework for constructing
instance-specific sparse partitioning policies before global
optimization. By combining variable-importance prediction,
candidate generation, and policy-conditioned relaxation-bound
prediction, LAP balances relaxation strength against
formulation complexity while requiring inexpensive
relaxation-based supervision. The selected policy initializes
the downstream solver while preserving its search procedures
and optimality guarantees.

Experiments with Alpine demonstrate stronger initial
relaxations and reduced optimization runtimes, including
online policy-selection costs. The SCIP experiments establish
compatibility with strong branching, while the ACOPF results
demonstrate the effectiveness of LAP on large, structured
nonconvex QCQPs.

An important direction for future work is improving the
scalability of LAP to larger and more densely coupled QCQPs
through efficient feature computation, candidate generation,
and cross-dimensional transfer of the policy scorer.
Extending LAP to adaptive multi-stage partitioning could
enable learned refinement throughout global optimization.
Quadratic reformulations also provide a pathway for extending
LAP to higher-degree polynomial optimization problems.

\section*{Acknowledgments}
The research conducted at Los Alamos National Laboratory was done under the auspices of the National Nuclear Security Administration of the U.S. Department of Energy under Contract No. 89233218CNA000001.
This work was supported by the Laboratory Directed Research
and Development program of Los Alamos National Laboratory
under project number 20250638DI.
This research was partly supported by the NSF AI Institute for Advances in Optimization (Awards 2112533 and 2620485).

\bibliography{aaai2027}

\newpage
\clearpage\appendix
\onecolumn
\section{Variable-Importance Estimation}
\label{app:importance-features}

\begin{table}[H]
\centering
\small
\caption{Per-variable features used for importance prediction.
All features are computed from the QCQP instance independently
of the partitioning policy and solver execution.
Here, $Q_{0,i}^{\mathrm{loc}}$ denotes the local objective
submatrix, $\operatorname{eig}(\cdot)$ denotes the eigenvalue
vector, and $\operatorname{vec}_i(\cdot)$ denotes the
variable-specific coefficient vector, as described below.}
\label{tab:importance-features}
\begin{tabular}{p{0.31\linewidth}p{0.62\linewidth}}
\toprule
\textbf{Feature} & \textbf{Definition} \\
\midrule
$|(r_0)_i|$
& Absolute linear objective coefficient of $x_i$. \\
$\sum_{j\neq i}|(Q_0)_{ij}|$
& Sum of absolute off-diagonal objective matrix entries
associated with $x_i$. \\
$\deg_i^{\mathrm{obj}}$
& Number of bilinear objective terms involving $x_i$. \\
$\max_{j\neq i}|(Q_0)_{ij}|$
& Maximum absolute off-diagonal objective matrix entry
associated with $x_i$. \\
\midrule
$\sum_{k=1}^{m}|(r_k)_i|$
& Sum of absolute linear constraint coefficients of $x_i$. \\
$\sum_{k=1}^{m}\sum_{j\neq i}|(Q_k)_{ij}|$
& Sum of absolute off-diagonal constraint matrix entries
associated with $x_i$. \\
$\deg_i^{\mathrm{con}}$
& Number of bilinear constraint terms involving $x_i$. \\
$\max_{k,j}|(Q_k)_{ij}|$
& Maximum absolute constraint quadratic matrix entry
associated with $x_i$. \\
\midrule
$\max|\operatorname{eig}(Q_{0,i}^{\mathrm{loc}})|$
& Largest eigenvalue magnitude of the objective submatrix
restricted to rows and columns incident to $x_i$. \\
$\min|\operatorname{eig}(Q_{0,i}^{\mathrm{loc}})|$
& Smallest eigenvalue magnitude of the same submatrix. \\
$\operatorname{cond}(Q_{0,i}^{\mathrm{loc}})$
& Condition number of the objective submatrix associated
with $x_i$. \\
\midrule
$\frac{1}{m}\sum_{k=1}^{m}
\operatorname{sim}(\operatorname{vec}_i(Q_0),
\operatorname{vec}_i(Q_k))$
& Mean cosine similarity between objective and constraint
quadratic coefficient vectors incident to $x_i$. \\
$\frac{1}{m}\sum_{k=1}^{m}
\operatorname{sim}(\operatorname{vec}_i(r_0),
\operatorname{vec}_i(r_k))$
& Mean cosine similarity between objective and constraint
linear coefficient vectors associated with $x_i$. \\
\bottomrule
\end{tabular}
\end{table}
\FloatBarrier
\newpage

\section{Candidate Policy Generation}
\label{app:policy-generation}

\begin{algorithm}[H]
\caption{Sparse Candidate Policy Generation}
\label{alg:policy-generation}
\small
\begin{algorithmic}[1]
\REQUIRE Importance scores $\rho\in[0,1]^n$;
maximum breakpoint count $d$;
budgets $\mathcal{B}\subseteq
[n\cdot d\cdot\varepsilon_{\mathrm{clip}},n\cdot d(1-\varepsilon_{\mathrm{clip}})]$;
candidate counts $\{M_B\}_{B\in\mathcal{B}}$;
sampling parameters $(a,\varepsilon_{\mathrm{clip}},\omega,\nu,\sigma)$;
generation mode (guided or random).
\ENSURE Candidate policy collection $\mathcal{C}$.
\STATE $\mathcal{C}\gets\emptyset$
\FOR{each budget $B\in\mathcal{B}$}
    \IF{guided generation}
        \STATE Calibrate $b_B$ such that $\sum_{i=1}^{n}d\cdot p_i^{(B)}=B$,
        where $p_i^{(B)}=\operatorname{clip}
        (\operatorname{sigmoid}(a(\rho_i-b_B)),
        \varepsilon_{\mathrm{clip}},1-\varepsilon_{\mathrm{clip}})$.
    \ELSE
        \STATE Set $p_i^{(B)}\gets B/(n\cdot d)$ for every $i$.
    \ENDIF
    \FOR{$t=1,\ldots,M_B$}
        \FOR{$i=1,\ldots,n$}
            \STATE Sample $U_i\sim\mathcal{U}(0,1)$.
            \IF{$U_i<\omega$}
                \STATE Sample $A_i\sim\operatorname{Bernoulli}(p_i^{(B)})$;
                set $K_i^{\mathrm{prop}}\gets d\cdot A_i$.
            \ELSE
                \STATE Sample $\zeta_i\sim\operatorname{Beta}
                (\nu\cdot p_i^{(B)},\nu(1-p_i^{(B)}))$.
                \STATE Sample $K_i^{\mathrm{prop}}\sim
                \operatorname{Binomial}(d,\zeta_i)$.
            \ENDIF
            \STATE Sample $\mathcal{J}_i\subseteq\{1,\ldots,d\}$
            uniformly without replacement, with
            $|\mathcal{J}_i|=K_i^{\mathrm{prop}}$.
            \STATE $S_i\gets\emptyset$.
            \FOR{each $j\in\mathcal{J}_i$}
                \STATE Sample $\xi_{ij}\sim\mathcal{N}(0,\sigma^2)$.
                \STATE $P_{i,j+1}^{\mathrm{prop}}\gets
                \operatorname{clip}(j/(d+1)+\xi_{ij},0,1)$.
                \IF{$0<P_{i,j+1}^{\mathrm{prop}}<1$}
                    \STATE $S_i\gets S_i\cup\{P_{i,j+1}^{\mathrm{prop}}\}$.
                \ENDIF
            \ENDFOR
            \STATE $K_i\gets|S_i|$; sort $S_i$ in increasing order.
            \STATE $P_i\gets(0,\underbrace{0,\ldots,0}_{d-K_i},
            \operatorname{sort}(S_i),1)$, concatenating the sorted sequence.
            \STATE $Z_i\gets(\underbrace{0,\ldots,0}_{d-K_i},
            \underbrace{1,\ldots,1}_{K_i})$.
        \ENDFOR
        \STATE Add the effective policy $(Z,P)$ to $\mathcal{C}$.
    \ENDFOR
\ENDFOR
\RETURN $\mathcal{C}$
\end{algorithmic}
\end{algorithm}
\paragraph{Experimental configuration.}
The target breakpoint budgets are set to
$\mathcal{B}=\{0.1,0.3,0.5,0.7,0.9\}\cdot nd$.
For policy-scorer training, 20 importance-guided candidates
are generated per instance. At inference, the evaluation
pool consists of 800 importance-guided and 200 random
candidates. The sampling parameters are set to
$a=10$, $\epsilon_{\mathrm{clip}}=0.01$,
$\omega=0.5$, $\nu=5$, and $\sigma=0.2$.
The importance normalization uses
$\epsilon_{\mathrm{norm}}=10^{-6}$.
\FloatBarrier
\newpage
\section{Policy-Conditioned Graph Neural Network}
\label{app:gnn}

\subsection{Node and Edge Features}
\label{app:gnn-features}

\begin{table}[H]
\centering
\small
\caption{Node features of the policy-conditioned tripartite
 graph. The feature vector of each node is obtained by
 concatenating the corresponding entries in the order shown.
 The index $k=0$ denotes the objective node.}
\label{tab:gnn-node-features}
\begin{tabular}{p{0.2\linewidth}p{0.2\linewidth}p{0.52\linewidth}}
\toprule
\textbf{Node type} & \textbf{Feature} & \textbf{Definition} \\
\midrule
Variable
& $x_i^{\mathrm{pre}}$
& Presolve value of $x_i$, normalized to $[0,1]$. \\
& $x_i^{\mathrm{mc}}$
& Value of $x_i$ in the unpartitioned McCormick relaxation. \\
& $K_i$
& Number of effective interior partition points. \\
& $P_{i,2},\ldots,P_{i,d+1}$
& Normalized coordinates of the interior point slots,
including inactive entries. \\
& $Z_{i1},\ldots,Z_{id}$
& Effective binary activation mask. \\
\midrule
Quadratic
& $(Q_0)_{ij},\ldots,(Q_m)_{ij}$
& Quadratic matrix entries associated with $x_i\cdot x_j$
in the objective and all constraints. \\
& $W_{ij}^{\mathrm{pre}}$
& Presolve lifted-variable value associated with $x_i\cdot x_j$. \\
& $W_{ij}^{\mathrm{mc}}$
& Lifted-variable value in the unpartitioned
McCormick relaxation. \\
\midrule
Objective and constraint
& $\operatorname{eig}(Q_k)$
& Eigenvalue vector of the quadratic matrix $Q_k$. \\
& $\operatorname{sim}(Q_k,Q_0)$
& Cosine similarity between the vectorized quadratic
matrices $Q_k$ and $Q_0$. \\
& $\operatorname{sim}(r_k,r_0)$
& Cosine similarity between the linear coefficient
vectors $r_k$ and $r_0$. \\
& $f_k^{\mathrm{pre}}$
& Objective or constraint function value at the presolve solution. \\
& $f_k^{\mathrm{mc}}$
& Objective or constraint function value at the
unpartitioned McCormick relaxation solution. \\
\bottomrule
\end{tabular}
\end{table}

\begin{table}[H]
\centering
\small
\caption{Edge relations and associated scalar features.
Each relation supports message passing in both directions.
For a square term ($i=j$), the variable--quadratic relation
contains one connection with edge feature $2$.}
\label{tab:gnn-edge-features}
\begin{tabular}{lll}
\toprule
\textbf{Edge type} & \textbf{Connection} & \textbf{Feature} \\
\midrule
Variable--quadratic
& $\mathsf{x}_i,\mathsf{x}_j\leftrightarrow\mathsf{w}_{ij}$
& $1$ if $i\neq j$, $2$ if $i=j$ \\
Variable--constraint
& $\mathsf{x}_i\leftrightarrow\mathsf{c}_k$
& $(r_k)_i$ \\
Quadratic--constraint
& $\mathsf{w}_{ij}\leftrightarrow\mathsf{c}_k$
& $(Q_k)_{ij}$ \\
\bottomrule
\end{tabular}
\end{table}

\subsection{Message Passing}
\label{app:gnn-message-passing}

Let $\mathsf{x}\in\mathcal{V}_x$,
$\mathsf{w}\in\mathcal{V}_w$, and
$\mathsf{c}\in\mathcal{V}_c$ denote variable, quadratic-term,
and objective/constraint nodes, respectively.
Initial node embeddings are obtained through type-specific
feature encoders.

For a node $s$ of type $a$, define the aggregation of
messages from neighboring nodes of type $b$ as
\[
\mathcal{M}_{b\to a}(s;H_b)
=
\sum_{j\in\mathcal{N}_{b\to a}(s)}
\mu_{b\to a}(h_j,e_{js}),
\]
where $\mathcal{N}_{b\to a}(s)$ denotes the neighbors
under relation $b\to a$, and $H_b$ contains the current
embeddings of nodes of type $b$.

Each message-passing round $t$ consists of four sequential
updates:
\begin{align}
\widetilde h_{\mathsf{w}}^{(t)}
&=F_{w,1}\left(h_{\mathsf{w}}^{(t)},
\mathcal{M}_{x\to w}(\mathsf{w};H_x^{(t)})\right),\\
h_{\mathsf{c}}^{(t+1)}
&=F_c\left(h_{\mathsf{c}}^{(t)},
\mathcal{M}_{x\to c}(\mathsf{c};H_x^{(t)}),
\mathcal{M}_{w\to c}(\mathsf{c};\widetilde H_w^{(t)})\right),\\
h_{\mathsf{w}}^{(t+1)}
&=F_{w,2}\left(\widetilde h_{\mathsf{w}}^{(t)},
\mathcal{M}_{c\to w}(\mathsf{w};H_c^{(t+1)})\right),\\
h_{\mathsf{x}}^{(t+1)}
&=F_x\left(h_{\mathsf{x}}^{(t)},
\mathcal{M}_{c\to x}(\mathsf{x};H_c^{(t+1)}),
\mathcal{M}_{w\to x}(\mathsf{x};H_w^{(t+1)})\right).
\end{align}
Here, $\widetilde H_w^{(t)}$ contains the intermediate
quadratic-node embeddings after the first update.
After $T$ rounds, the final embeddings are pooled and
processed according to Section~\ref{sec:lb-gnn}.

\paragraph{Learning configuration.}
The variable-importance predictor uses histogram-based
gradient boosting with a maximum of 100 iterations,
a learning rate of $0.1$, a minimum of 10 samples per
leaf, and an early-stopping patience of 10 iterations.
The tripartite GNN uses a hidden dimension of 64,
three message-passing rounds, and $\tanh$ activations.
Training uses the Adam optimizer with a learning rate
of $10^{-4}$, a batch size of 32, and a maximum of
300 epochs with an early-stopping patience of 10 epochs.
The training objective uses a Huber threshold of
$\delta=0.1$, a ranking weight of
$\lambda_{\mathrm{rank}}=0.5$, and a ranking margin
of $\gamma=0.1$.
\section{Theoretical Analysis}
\label{app:theory}

\subsection{Properties of Guided Policy Generation}
\label{app:sampling-proof}

\begin{proposition}[Properties of guided sampling]
\label{prop:guided-sampling}

Fix the importance vector $\rho$ and budget $B$, and write
$p_i=p_i^{(B)}$ for brevity.
Let $Z_{ij}^{\mathrm{prop}}=\mathbf{1}[j\in\mathcal{J}_i]$
denote the proposal mask before breakpoint processing.
The guided sampling procedure satisfies the following:

\begin{enumerate}
    \item \textbf{Marginal alignment:}
    \[
    \mathbb{E}[K_i^{\mathrm{prop}}\mid\rho,B]=d\cdot p_i,
    \qquad
    \mathbb{P}(Z_{ij}^{\mathrm{prop}}=1\mid\rho,B)=p_i.
    \]

    \item \textbf{Monotone importance alignment:}
    For $a>0$, $\rho_i\geqslant\rho_j$ implies
    \[
    \mathbb{E}[K_i^{\mathrm{prop}}\mid\rho,B]
    \geqslant
    \mathbb{E}[K_j^{\mathrm{prop}}\mid\rho,B].
    \]

    \item \textbf{Controllable dispersion:}
    \[
    \operatorname{Var}(K_i^{\mathrm{prop}}\mid\rho,B)
    =
    p_i(1-p_i)
    \left[
    \omega\cdot d^2+
    (1-\omega)d\cdot\frac{d+\nu}{\nu+1}
    \right].
    \]
\end{enumerate}
These properties apply to proposed partition points before
boundary removal and deduplication.
\end{proposition}

\begin{proof}
\textit{Marginal alignment.}
The scaled Bernoulli component has mean $d\cdot p_i$.
For the Beta-binomial component, the latent probability
satisfies $\mathbb{E}[\zeta_i\mid\rho,B]=p_i$,
and the conditional Binomial mean is $d\cdot\zeta_i$.
Taking expectations gives the component mean $d\cdot p_i$.
Since both components have the same mean,
\[
\mathbb{E}[K_i^{\mathrm{prop}}\mid\rho,B]=d\cdot p_i.
\]
Conditional on $K_i^{\mathrm{prop}}$, uniform sampling
without replacement gives
\[
\mathbb{P}(Z_{ij}^{\mathrm{prop}}=1
\mid K_i^{\mathrm{prop}},\rho,B)
=
\frac{K_i^{\mathrm{prop}}}{d}.
\]
Taking expectations yields the marginal activation
probability $p_i$.

\textit{Monotone importance alignment.}
For $a>0$, the sigmoid transformation and clipping
operation preserve the ordering of importance scores.
Since the intercept $b_B$ is shared across variables,
$\rho_i\geqslant\rho_j$ implies $p_i\geqslant p_j$.
The result follows from the expectation property.

\textit{Controllable dispersion.}
The scaled Bernoulli and Beta-binomial components have
conditional variances
\[
d^2\cdot p_i(1-p_i)
\quad\text{and}\quad
d\cdot p_i(1-p_i)\frac{d+\nu}{\nu+1},
\]
respectively. Since both components have the same mean,
the law of total variance gives
\[
\begin{aligned}
\operatorname{Var}(K_i^{\mathrm{prop}}\mid\rho,B)
&=
\omega\cdot d^2\cdot p_i(1-p_i)\\
&\quad+
(1-\omega)d\cdot p_i(1-p_i)
\frac{d+\nu}{\nu+1},
\end{aligned}
\]
which yields the stated expression.
\end{proof}

\subsection{Permutation Invariance of the Surrogate}
\label{app:permutation-proof}

\begin{proposition}[Permutation invariance]
\label{prop:permutation-invariance}

Let $\mathcal{G}'$ be obtained from $\mathcal{G}$ through
a type-preserving node permutation $\kappa$ that preserves
node features, edge features, and relation types.
The policy-conditioned surrogate satisfies
\[
\psi_{\mathrm{LB}}(\mathcal{G}')
=
\psi_{\mathrm{LB}}(\mathcal{G}).
\]
\end{proposition}

\begin{proof}
Shared type-specific feature encoders imply that
\[
h_{\kappa(i)}^{\prime(0)}=h_i^{(0)}.
\]
Suppose that the corresponding embeddings are equal
before a message-passing update.
Because $\kappa$ preserves relation-specific neighborhoods
and edge features,
\[
\sum_{j'\in\mathcal{N}'_r(\kappa(i))}
\mu_r(h'_{j'},e'_{j',\kappa(i)})
=
\sum_{j\in\mathcal{N}_r(i)}
\mu_r(h_j,e_{ji}).
\]
Applying the same type-specific update function preserves
equality of the corresponding embeddings.
By induction over the sequential updates and message-passing
rounds,
\[
h_{\kappa(i)}^{\prime(T)}=h_i^{(T)}.
\]
Type-wise mean pooling is invariant to this permutation:
\[
\frac{1}{|\mathcal{V}'_\tau|}
\sum_{i'\in\mathcal{V}'_\tau}h_{i'}^{\prime(T)}
=
\frac{1}{|\mathcal{V}_\tau|}
\sum_{i\in\mathcal{V}_\tau}h_i^{(T)}.
\]
The pooled embeddings are therefore identical for all
node types $\tau\in\{x,w,c\}$. Applying the same MLP
readout gives
\[
\psi_{\mathrm{LB}}(\mathcal{G}')
=
\psi_{\mathrm{LB}}(\mathcal{G}).
\]
\end{proof}

\subsection{Policy-Selection Error Bound}
\label{app:selection-proof}

\begin{proposition}[Within-pool selection guarantee]
\label{prop:selection-guarantee}

Let $\mathcal{C}=\mathcal{C}_{\mathrm{eval}}(I)$ be a
nonempty finite candidate pool, and let
$\pi^\star$ be selected according to
Equation~\eqref{eq:single-level}.
For the maximum prediction error
\[
\epsilon_{\mathcal{C}}
=
\max_{\pi\in\mathcal{C}}
\left|\widehat J_I(\pi)-J_I(\pi)\right|,
\]
the selected policy satisfies
\[
J_I(\pi^\star)
\geqslant
\max_{\pi\in\mathcal{C}}J_I(\pi)
-2\cdot\epsilon_{\mathcal{C}}.
\]
\end{proposition}

\begin{proof}
Let
\[
\pi^{\mathrm{opt}}
\in\arg\max_{\pi\in\mathcal{C}}J_I(\pi)
\]
denote a candidate maximizing the true penalized score.
By the definition of $\epsilon_{\mathcal{C}}$,
\[
\begin{aligned}
J_I(\pi^\star)
&\geqslant
\widehat J_I(\pi^\star)-\epsilon_{\mathcal{C}}\\
&\geqslant
\widehat J_I(\pi^{\mathrm{opt}})
-\epsilon_{\mathcal{C}}\\
&\geqslant
J_I(\pi^{\mathrm{opt}})-2\cdot\epsilon_{\mathcal{C}}.
\end{aligned}
\]
The second inequality follows from the optimality of
$\pi^\star$ under the predicted score.
Substituting
$J_I(\pi^{\mathrm{opt}})=
\max_{\pi\in\mathcal{C}}J_I(\pi)$
establishes the result.
\end{proof}

\FloatBarrier
\newpage
\section{Benchmark Datasets and Evaluation Metrics}
\label{app:benchmarks}
\paragraph{Computational environment.}
Experiments are conducted on an Apple M4 Pro processor
with 24 GB of unified memory, using Alpine.jl 0.5.7,
SCIP 10.0.0, Gurobi 12.0.3, and Ipopt 3.14.19.
\subsection{Synthetic Benchmark Instances}

The synthetic benchmarks follow the instance-generation
protocol of Strong Partitioning \citekannan{}.
Each problem family and dimension contains $1{,}000$
instances with shared quadratic interaction structure
and varying problem coefficients.
All original decision variables are bounded in $[0,1]$.

\begin{table}[H]
\centering
\small
\setlength{\tabcolsep}{5pt}
\caption{Synthetic benchmark dimensions, including lifted
variables and their associated nonlinear constraints.}
\label{tab:problem-sizes}
\begin{tabular}{lrrrrrrr}
\toprule
& & \multicolumn{3}{c}{Auxiliary and total variables}
& \multicolumn{3}{c}{Constraints} \\
\cmidrule(lr){3-5}
\cmidrule(lr){6-8}
Family & $n$ & Bilinear & Square & Total
& Linear & Nonlinear & Total \\
\midrule
Bilinear & 20 & 100 & 0  & 120 & 24 & 100 & 124 \\
QCQP     & 20 & 100 & 5  & 125 & 24 & 105 & 129 \\
Bilinear & 50 & 250 & 0  & 300 & 60 & 250 & 310 \\
QCQP     & 50 & 250 & 12 & 312 & 60 & 262 & 322 \\
\bottomrule
\end{tabular}
\end{table}

Ten-fold cross-validation is performed within each problem
family and dimension. For each problem family, a single
variable-importance predictor trained on $n=20$ instances
is shared across all ten evaluation folds at $n=50$.
Separate importance predictors are trained for the bilinear
and general QCQP families. The policy-conditioned bound
predictor is trained separately for each problem dimension.

\subsection{Evaluation Metrics}
\label{app:evaluation-metrics}

\paragraph{Effective optimality gap.}
The effective first-iteration optimality gap is defined as
\[
g_{\mathrm{root}}
=
\max\left\{
10^{-4},
\frac{v^\star-LB_{\mathrm{root}}}
{10^{-6}+|v^\star|}
\right\},
\]
where $v^\star$ denotes the globally certified optimal
objective value for the instance, shared across all
compared methods, and $\mathrm{LB}_{\mathrm{root}}$
denotes the lower bound obtained after the first
partitioned relaxation solve.
The reported aggregate $\mathrm{Gap}_{\mathrm{root}}$
is $10^4$ times the geometric mean of the per-instance
effective gaps $g_{\mathrm{root}}$.
An instance is considered to have closed its initial
gap when $g_{\mathrm{root}}=10^{-4}$.

\paragraph{Runtime.}
For a collection of runtimes
$t=(t_1,\ldots,t_N)$ measured in seconds, the shifted
geometric mean is
\[
\operatorname{ShiftedGM}(t)
=
\exp\left(
\frac{1}{N}\sum_{i=1}^{N}\log(t_i+10)
\right)-10.
\]
For all-instance runtime comparisons, downstream solver
runtimes of timed-out instances are recorded at the
$7{,}200$-second limit. End-to-end runtime is computed
for each instance as
\[
t_i^{\mathrm{total}}
=
t_i^{\mathrm{LAP}}+t_i^{\mathrm{solver}},
\]
where $t_i^{\mathrm{LAP}}$ includes instance-feature
computation, candidate generation, graph construction,
surrogate inference, policy selection, and initialization.
The shifted GM is then applied to the per-instance total runtimes.

\paragraph{Residual optimality gap.}
For instances reaching the solver time limit, the residual
optimality gap is
\[
g_{\mathrm{TLE}}
=
\frac{UB-LB}{10^{-6}+|UB|},
\]
where $UB$ and $LB$ are the incumbent upper bound and
certified lower bound returned at termination.
Residual gaps are aggregated using the geometric mean
over timed-out instances.

\FloatBarrier
\newpage
\section{Additional Experimental Results}
\label{app:additional-results}

\subsection{Solution Times}

\begin{table}[H]
\centering
\small
\setlength{\tabcolsep}{4pt}
\caption{Downstream Alpine solver runtimes in seconds.
LAP-GNN and LAP-FCNN use graph-based and flattened
fully connected policy scorers, respectively.
For LAP and SP-ML, the suffixes 2 and 4 give the interior
partition-point count $d$: LAP uses up to $d$ points per variable,
while SP-ML uses $d$ points per partitioned variable.
Runtime statistics are computed over instances solved
within the $7{,}200$-second solver time limit and exclude
partition-policy selection costs.
TLE denotes the number of timed-out instances, and
TLE Gap denotes the geometric mean of their residual
optimality gaps.}
\label{tab:extended-runtime}
\begin{tabular}{llrrrrrr}
\toprule
& & \multicolumn{4}{c}{Solver runtime (s)} & & \\
\cmidrule(lr){3-6}
Family & Method & Shifted GM & Median & Min & Max & TLE & TLE Gap \\
\midrule
Bilinear, $n=20$
& Default   & 22.3 & 21.9 & 10.8 & 129.7 & 0 & -- \\
& SP-ML2    & 11.2 & 6.9  & 5.0  & 109.3 & 0 & -- \\
& SP-ML4    & 10.4 & 6.2  & 3.1  & 104.8 & 0 & -- \\
& LAP-GNN2  & 9.8  & 6.8  & 4.3  & 96.2  & 0 & -- \\
& LAP-GNN4  & 8.0  & 6.2  & 3.4  & 95.7  & 0 & -- \\
& LAP-FCNN2 & 13.5 & 7.6  & 4.2  & 102.9 & 0 & -- \\
& LAP-FCNN4 & 10.4 & 7.4  & 3.9  & 94.4  & 0 & -- \\
\midrule
Bilinear, $n=50$
& Default   & 405.7 & 321.9 & 71.7 & 6729.9 & 23
& $3.1\times10^{-4}$ \\
& SP-ML2    & 132.7 & 109.3 & 4.6  & 6019.4 & 4
& $2.2\times10^{-4}$ \\
& SP-ML4    & -- & -- & -- & -- & -- & -- \\
& LAP-GNN2  & 122.4 & 102.9 & 13.4 & 6922.1 & 4
& $3.2\times10^{-4}$ \\
& LAP-GNN4  & 99.6  & 94.4  & 14.7 & 6041.4 & 3
& $1.8\times10^{-4}$ \\
& LAP-FCNN2 & 141.2 & 122.4 & 16.4 & 5966.3 & 5
& $2.9\times10^{-4}$ \\
& LAP-FCNN4 & 120.6 & 108.6 & 14.2 & 6332.9 & 5
& $1.3\times10^{-4}$ \\
\midrule
QCQP, $n=20$
& Default   & 44.7 & 35.2 & 5.3 & 279.1 & 0 & -- \\
& SP-ML2    & 15.6 & 12.1 & 4.8 & 173.0 & 0 & -- \\
& SP-ML4    & 13.4 & 9.8  & 2.9 & 123.3 & 0 & -- \\
& LAP-GNN2  & 14.9 & 8.6  & 3.3 & 162.1 & 0 & -- \\
& LAP-GNN4  & 12.2 & 7.5  & 2.4 & 114.5 & 0 & -- \\
& LAP-FCNN2 & 16.6 & 13.2 & 3.6 & 192.4 & 0 & -- \\
& LAP-FCNN4 & 14.4 & 9.4  & 3.2 & 151.2 & 0 & -- \\
\midrule
QCQP, $n=50$
& Default   & 292.0 & 255.6 & 28.5 & 5112.9 & 3
& $9.6\times10^{-4}$ \\
& SP-ML2    & 122.6 & 125.6 & 14.1 & 5765.9 & 1
& $2.9\times10^{-4}$ \\
& SP-ML4    & -- & -- & -- & -- & -- & -- \\
& LAP-GNN2  & 109.5 & 116.4 & 15.2 & 6202.3 & 0 & -- \\
& LAP-GNN4  & 98.2  & 109.7 & 13.9 & 5804.3 & 0 & -- \\
& LAP-FCNN2 & 133.2 & 132.5 & 14.9 & 5922.9 & 1
& $3.3\times10^{-4}$ \\
& LAP-FCNN4 & 118.6 & 113.2 & 16.3 & 5814.7 & 1
& $2.9\times10^{-4}$ \\
\bottomrule
\end{tabular}
\end{table}
\FloatBarrier
\newpage
\subsection{Initial Relaxation Quality}

\begin{table}[H]
\centering
\small
\setlength{\tabcolsep}{5pt}
\caption{Effective first-iteration optimality gaps across
$1{,}000$ instances per problem family and dimension.
Gap statistics are scaled by $10^4$.
The final column reports the percentage of instances
reaching the target optimality gap of $10^{-4}$
after the first iteration.}
\label{tab:extended-root-gap}
\begin{tabular}{llrrrrr}
\toprule
& & \multicolumn{4}{c}{$10^4\times$ Effective gap} & \\
\cmidrule(lr){3-6}
Family & Method & Shifted GM & Median & Min & Max & Target gap (\%) \\
\midrule
Bilinear, $n=20$
& Default   & 2869 & 3324 & 734 & 4805 & 0 \\
& SP-ML2    & 16 & 19 & 1 & 1421 & 18.9 \\
& SP-ML4    & 22 & 36 & 1 & 994  & 14.5 \\
& LAP-GNN2  & 16 & 19 & 1 & 1582 & 19.1 \\
& LAP-GNN4  & 20 & 26 & 1 & 1279 & 17.5 \\
& LAP-FCNN2 & 17 & 23 & 1 & 1770 & 15.4 \\
& LAP-FCNN4 & 22 & 33 & 1 & 1621 & 12.9 \\
\midrule
Bilinear, $n=50$
& Default   & 147 & 192 & 1 & 454  & 0 \\
& SP-ML2    & 9.5 & 9.4 & 1 & 4941 & 5.6 \\
& SP-ML4    & -- & -- & -- & -- & -- \\
& LAP-GNN2  & 8.7 & 8.7 & 1 & 5103 & 6.2 \\
& LAP-GNN4  & 8.2 & 7.9 & 1 & 5282 & 6.8 \\
& LAP-FCNN2 & 9.8 & 10.3 & 1 & 4503 & 5.2 \\
& LAP-FCNN4 & 9.4 & 9.0 & 1 & 5644 & 5.5 \\
\midrule
QCQP, $n=20$
& Default   & 627 & 784 & 30 & 2064 & 0 \\
& SP-ML2    & 20 & 25 & 1 & 578 & 2.0 \\
& SP-ML4    & 15 & 17 & 1 & 668 & 14.7 \\
& LAP-GNN2  & 25 & 28 & 1 & 562 & 3.1 \\
& LAP-GNN4  & 22 & 24 & 1 & 603 & 9.5 \\
& LAP-FCNN2 & 31 & 29 & 1 & 591 & 2.3 \\
& LAP-FCNN4 & 21 & 32 & 1 & 738 & 10.2 \\
\midrule
QCQP, $n=50$
& Default   & 80.8 & 104 & 6.3 & 282 & 0 \\
& SP-ML2    & 4.8 & 5.3 & 1 & 148 & 14.9 \\
& SP-ML4    & -- & -- & -- & -- & -- \\
& LAP-GNN2  & 4.2 & 5.2 & 1 & 139 & 15.2 \\
& LAP-GNN4  & 2.9 & 4.9 & 1 & 127 & 16.9 \\
& LAP-FCNN2 & 5.3 & 5.6 & 1 & 158 & 13.4 \\
& LAP-FCNN4 & 4.9 & 6.2 & 1 & 165 & 15.1 \\
\bottomrule
\end{tabular}
\end{table}
\subsection{Importance Guidance Ablation}

\begin{table}[H]
\centering
\small
\caption{Importance-guidance ablation on a common subset
of $100$ randomly selected $n=50$ QCQP instances.
The random variant replaces learned importance scores
with independent $\mathcal{U}(0,1)$ samples during
training and inference, with the policy scorer retrained
and all other settings fixed.
Reported downstream solver runtimes are in seconds and
exclude policy-selection costs.}
\label{tab:importance-ablation}
\begin{tabular}{llrrrr}
\toprule
Partition size & Variant & Shifted GM & Median & Min & Max \\
\midrule
$d=2$ & LAP-GNN2 (full)
& 98.2 & 106.3 & 16.2 & 5802.1 \\
& LAP-GNN2 (random)
& 162.3 & 155.2 & 28.3 & 5922.4 \\
\midrule
$d=4$ & LAP-GNN4 (full)
& 93.3 & 102.0 & 15.9 & 5503.3 \\
& LAP-GNN4 (random)
& 154.2 & 139.8 & 20.1 & 5623.0 \\
\bottomrule
\end{tabular}
\end{table}

\FloatBarrier
\newpage
\section{Computational Costs}
\label{app:computational-costs}

\subsection{Offline Supervision}

\begin{table}[H]
\centering
\small
\caption{Per-instance candidate-labeling costs in seconds
for policy-scorer supervision, including initial relaxation
evaluations for $20$ candidate policies.
Variable-importance supervision incurs a separate
per-instance cost (shifted GM) of $11.95$ seconds for bilinear
instances and $7.91$ seconds for general QCQPs at $n=20$.}
\label{tab:offline-labeling}
\begin{tabular}{llrrrr}
\toprule
Problem family & Method & Shifted GM & Median & Min & Max \\
\midrule
Bilinear, $n=20$ & LAP-GNN2 & 41.7 & 39.8 & 32.1 & 79.4 \\
                 & LAP-GNN4 & 47.8 & 44.2 & 35.0 & 100.6 \\
Bilinear, $n=50$ & LAP-GNN2 & 791  & 834  & 458  & 1932 \\
\midrule
QCQP, $n=20$     & LAP-GNN2 & 40.8 & 43.6 & 22.7 & 96.3 \\
                 & LAP-GNN4 & 45.3 & 47.9 & 29.5 & 112.7 \\
QCQP, $n=50$     & LAP-GNN2 & 313  & 285  & 201  & 896 \\
\bottomrule
\end{tabular}
\end{table}

\subsection{Online Computational Costs}

\begin{table}[H]
\centering
\small
\caption{Downstream solver and end-to-end runtimes
(shifted GM, seconds) for LAP-GNN2 on $n=50$ instances.
End-to-end runtime includes feature computation,
candidate generation, graph construction, surrogate
inference, policy selection, and solver initialization.
Both statistics are aggregated over all instances,
with timed-out downstream solver runs recorded at
$7{,}200$ seconds.}
\label{tab:online-runtime}
\begin{tabular}{lrr}
\toprule
Problem family & Solver runtime & End-to-end runtime \\
\midrule
Bilinear & 124.5 & 128.2 \\
QCQP     & 109.5 & 115.3 \\
\bottomrule
\end{tabular}
\end{table}

\FloatBarrier
\newpage
\section{Alpine Configuration}
\label{app:alpine}
\begin{table}[H]
\centering
\caption{Alpine configuration used in partitioning experiments.}
\label{tab:alpine-settings}
\begin{tabular}{ll}
\toprule
\textbf{Setting} & \textbf{Value} \\
\midrule
Time limit & 7,200 s \\
Relative optimality gap & $10^{-4}$ \\
Absolute gap & 0 \\
Threads & 1 \\
\midrule
Maximum Alpine iterations & 99 \\
Alpine bound tightening & Off \\
Alpine bound propagation & Off \\
Gurobi presolve & Off \\
Separation and cuts & Automatic \\
Symmetry handling & Automatic \\
Gurobi primal heuristics & Default (0.05) \\
Gurobi branching & Automatic \\
Gurobi random seed & 0 \\
Local NLP solver & Ipopt \\
\midrule
Partition refinement method & Adaptive \\
Partition scaling factor & 10 \\
Bounding MIP relative gap & $10^{-7}$ \\
Bounding MIP absolute gap & $10^{-6}$ \\
\bottomrule
\end{tabular}
\end{table}

\FloatBarrier
\newpage
\section{SCIP Strong-Branching Configuration}
\label{app:scip}
\paragraph{Partition initialization.}
SCIP + LAP uses the selected breakpoints and variable bounds
to partition each domain, leaving variables without breakpoints
unchanged. Binary selectors and auxiliary constraints encode
piecewise convex relaxations of quadratic terms. The resulting
MINLP retains $W_{ij}=x_ix_j$ and $W_{ii}=x_i^2$ exactly.
Because the partitions cover the full domains, projection onto
the original variables preserves the feasible set and global optimum.
\begin{table}[H]
\centering
\small
\caption{SCIP configuration used in the strong-branching
experiments. }
\label{tab:scip-settings}
\small
\begin{tabular}{ll}
\toprule
\textbf{Setting} & \textbf{Value} \\
\midrule
Time limit                          & $7{,}200$ seconds \\
Relative optimality gap             & $10^{-4}$ \\
Absolute optimality gap             & $0$ \\
Threads                             & $1$ \\
\midrule
Presolve                            & Off \\
Separation and cuts                 & Off \\
Symmetry handling                   & Off \\
Conflict analysis                   & Off \\
Sub-SCIPs                           & Off \\
General SCIP heuristics             & Off \\
Sub-NLP heuristic                   & On, frequency $1$ \\
\midrule
External nonlinear branching        & On \\
Branching method                    & Persistent LP-probe strong branching \\
Strong-branching candidates         & At most $8$ per decision \\
LP iterations per probe             & At most $1{,}000$ \\
Strong-branching-rule priority      & $200{,}000$ \\
Reliability branching priority      & $100{,}000$ \\
Reliability threshold               & $5$ observations \\
\bottomrule
\end{tabular}
\end{table}
\begin{figure}[H]
    \centering
    \includegraphics[width=0.83\linewidth]{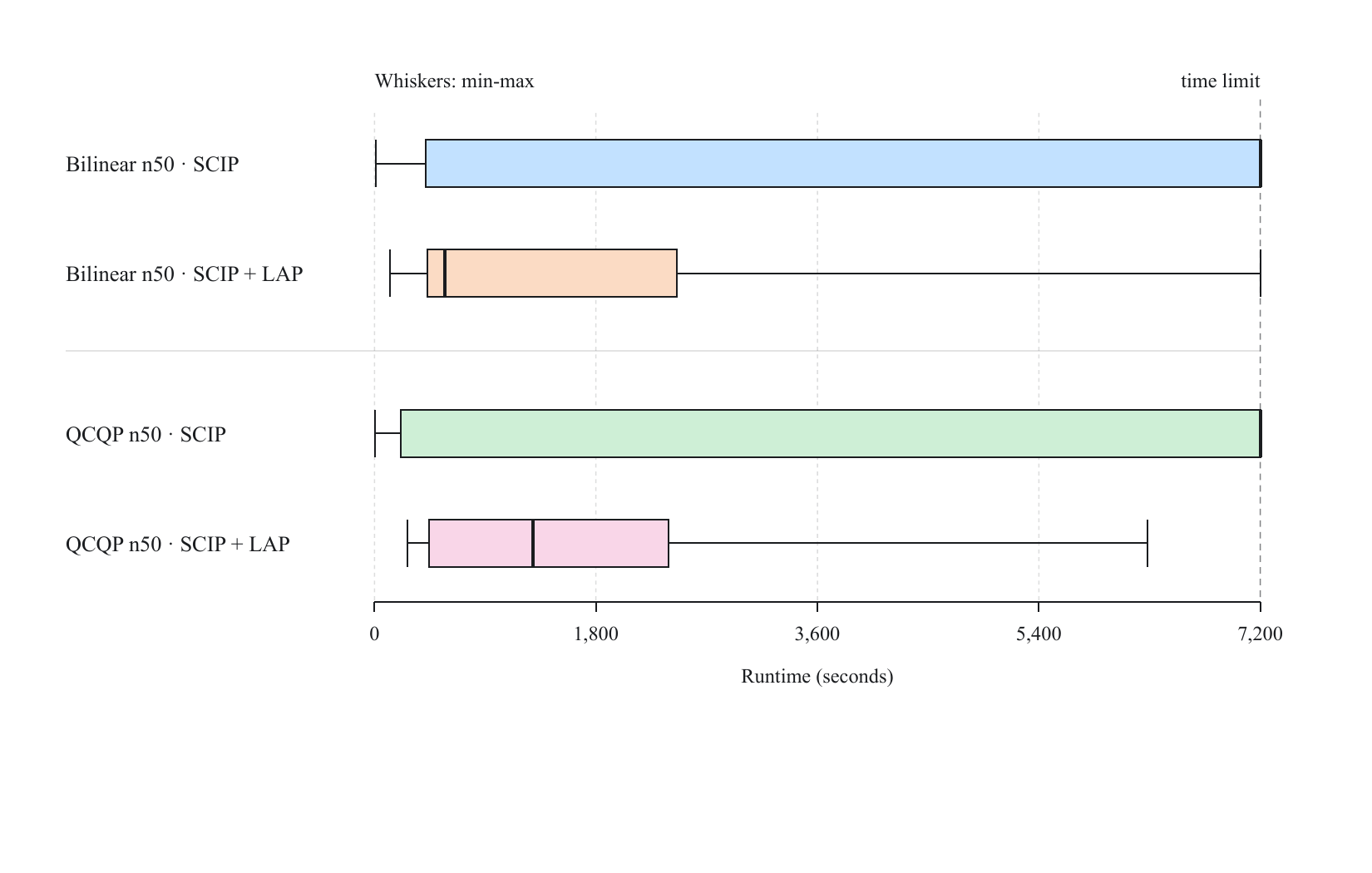}
\caption{Distribution of downstream SCIP solver runtimes
on bilinear and general QCQP benchmarks with $n=50$.
Boxes indicate interquartile ranges, center lines indicate
medians, and whiskers indicate minimum and maximum runtimes.
Timed-out runs are recorded at $7{,}200$ seconds, indicated
by the vertical dashed line. LAP preprocessing costs are
excluded.}\label{fig:SCIP}
\end{figure}

\FloatBarrier
\newpage
\section{AC Optimal Power Flow Formulation}
\label{app:acopf}

The ACOPF experiments use the PGLib Active Power Increase
(API) cases \texttt{pglib\_opf\_case30\_ieee\_\_api} and
\texttt{pglib\_opf\_case118\_ieee\_\_api}.
For each network, 1,000 operating-condition snapshots
are generated using PGLearn's open-source implementation,
of which 100 are randomly selected for testing.
Separate variable-importance predictors and policy-conditioned
GNNs are trained for each network using the remaining
900 snapshots. The formulation uses rectangular voltage coordinates
\cite{molzahn2019survey} and introduces lifted
voltage-product variables to obtain an exact QCQP
reformulation of the AC optimal power flow (ACOPF) problem.
Let $\mathcal{N}_{\mathrm{bus}}$, $\mathcal{E}_{\mathrm{br}}$,
and $\mathcal{G}_{\mathrm{gen}}$ denote the sets of buses,
branches, and generators, respectively, and let
$\mathcal{G}_{\mathrm{gen}}(i)$ denote the generators connected
to bus $i$.

\subsection{Rectangular Voltage Representation}

The complex voltage at bus $i$ is represented as
\[
\mathrm{Volt}_i=e_i+\mathrm{i}\cdot f_i,
\qquad i\in\mathcal{N}_{\mathrm{bus}},
\]
where $e_i$ and $f_i$ are its real and imaginary components.
Let $\mathrm{VM}_i=|\mathrm{Volt}_i|$ and $\theta_i$ denote
the voltage magnitude and phase angle, respectively.
Introduce the squared voltage magnitude
\begin{equation}
\label{eq:acopf-voltage-square}
\mathrm{VMsq}_i=\mathrm{VM}_i^2=e_i^2+f_i^2.
\end{equation}
For each branch $a=(i,j)\in\mathcal{E}_{\mathrm{br}}$, introduce
$c_a$ and $s_a$ corresponding to the real and imaginary
components of $\mathrm{Volt}_i\overline{\mathrm{Volt}_j}$:
\begin{equation}
\label{eq:acopf-voltage-products}
\begin{aligned}
c_a&=e_i\cdot e_j+f_i\cdot f_j,\\
s_a&=f_i\cdot e_j-e_i\cdot f_j.
\end{aligned}
\end{equation}
Equivalently,
\[
\begin{aligned}
c_a&=\mathrm{VM}_i\cdot\mathrm{VM}_j
\cdot\cos(\theta_i-\theta_j),\\
s_a&=\mathrm{VM}_i\cdot\mathrm{VM}_j
\cdot\sin(\theta_i-\theta_j).
\end{aligned}
\]
The quadratic equalities in Equations~\eqref{eq:acopf-voltage-square}
and~\eqref{eq:acopf-voltage-products} eliminate the
trigonometric expressions while preserving the exact
voltage relationships.

\subsection{Branch Power Flow Equations}

For each branch $a=(i,j)\in\mathcal{E}_{\mathrm{br}}$, let
$y_a=g_a+\mathrm{i}\cdot b_a$ denote its series admittance,
$b_a^{\mathrm{ch}}$ its total line-charging susceptance,
and $t_a=\tau_a\cdot\exp(\mathrm{i}\cdot\varphi_a)$ its complex
transformer tap ratio. The branch admittance matrix is
\[
Y_a=
\begin{pmatrix}
Y_a^{ff} & Y_a^{ft}\\
Y_a^{tf} & Y_a^{tt}
\end{pmatrix}
=
\begin{pmatrix}
\dfrac{y_a+\mathrm{i}\cdot b_a^{\mathrm{ch}}/2}{|t_a|^2}
& -\dfrac{y_a}{\overline{t_a}}\\[6pt]
-\dfrac{y_a}{t_a}
& y_a+\mathrm{i}\cdot b_a^{\mathrm{ch}}/2
\end{pmatrix}.
\]
For branches without transformers, $t_a=1$.
Write each admittance entry as
\[
Y_a^{rs}=G_a^{rs}+\mathrm{i}\cdot B_a^{rs},
\qquad r,s\in\{f,t\}.
\]
Let $(p_a^f,q_a^f)$ and $(p_a^t,q_a^t)$ denote the active
and reactive power injected into branch $a$ at its from
and to ends, respectively. In rectangular voltage
coordinates, the branch power flow equations are
\begin{equation}
\label{eq:acopf-branch-flow}
\begin{aligned}
p_a^f
&=G_a^{ff}(e_i^2+f_i^2)
+G_a^{ft}(e_ie_j+f_if_j)
+B_a^{ft}(f_ie_j-e_if_j),\\
q_a^f
&=-B_a^{ff}(e_i^2+f_i^2)
-B_a^{ft}(e_ie_j+f_if_j)
+G_a^{ft}(f_ie_j-e_if_j),\\
p_a^t
&=G_a^{tt}(e_j^2+f_j^2)
+G_a^{tf}(e_ie_j+f_if_j)
-B_a^{tf}(f_ie_j-e_if_j),\\
q_a^t
&=-B_a^{tt}(e_j^2+f_j^2)
-B_a^{tf}(e_ie_j+f_if_j)
-G_a^{tf}(f_ie_j-e_if_j).
\end{aligned}
\end{equation}
These equations are retained as quadratic equalities in
the rectangular voltage and branch-flow variables.

\subsection{Nodal Power Balance}

Let $p_g$ and $q_g$ denote the active and reactive power
output of generator $g$, and let $p_i^d$ and $q_i^d$
denote the corresponding demands at bus $i$.
Define $\mathcal{E}_{\mathrm{br}}^{\mathrm{out}}(i)$ and
$\mathcal{E}_{\mathrm{br}}^{\mathrm{in}}(i)$ as the sets of
branches originating and terminating at bus $i$, respectively.

Introduce active and reactive bus-injection variables
$p_i^{\mathrm{inj}}$ and $q_i^{\mathrm{inj}}$ satisfying
\[
\begin{aligned}
p_i^{\mathrm{inj}}
&=\sum_{g\in\mathcal{G}_{\mathrm{gen}}(i)}p_g-p_i^d,\\
q_i^{\mathrm{inj}}
&=\sum_{g\in\mathcal{G}_{\mathrm{gen}}(i)}q_g-q_i^d.
\end{aligned}
\]
Active and reactive power balance at each bus require
\begin{equation}
\label{eq:acopf-active-balance}
p_i^{\mathrm{inj}}
=
\sum_{a\in\mathcal{E}_{\mathrm{br}}^{\mathrm{out}}(i)}p_a^f
+\sum_{a\in\mathcal{E}_{\mathrm{br}}^{\mathrm{in}}(i)}p_a^t
+g_i^{\mathrm{sh}}(e_i^2+f_i^2),
\end{equation}
and
\begin{equation}
\label{eq:acopf-reactive-balance}
q_i^{\mathrm{inj}}
=
\sum_{a\in\mathcal{E}_{\mathrm{br}}^{\mathrm{out}}(i)}q_a^f
+\sum_{a\in\mathcal{E}_{\mathrm{br}}^{\mathrm{in}}(i)}q_a^t
-b_i^{\mathrm{sh}}(e_i^2+f_i^2),
\end{equation}
where $g_i^{\mathrm{sh}}$ and $b_i^{\mathrm{sh}}$ denote the
bus shunt conductance and susceptance. The injection
definitions are affine, while the corresponding balance
equations are quadratic when the shunt coefficients are nonzero.

\subsection{Operational Constraints}

\paragraph{Generator limits.}
The active and reactive generation outputs satisfy
\[
\underline p_g\leqslant p_g\leqslant\overline p_g,
\qquad
\underline q_g\leqslant q_g\leqslant\overline q_g,
\qquad g\in\mathcal{G}_{\mathrm{gen}}.
\]
Bounds on the bus-injection variables follow from the
corresponding generator limits and demands.

\paragraph{Voltage magnitude limits.}
Let $\mathrm{VM}_i^{\min}$ and $\mathrm{VM}_i^{\max}$ denote
the lower and upper voltage magnitude limits. These are
imposed through
\[
(\mathrm{VM}_i^{\min})^2\leqslant\mathrm{VMsq}_i
\leqslant(\mathrm{VM}_i^{\max})^2,
\qquad i\in\mathcal{N}_{\mathrm{bus}}.
\]
The rectangular voltage components consequently satisfy
\[
-\mathrm{VM}_i^{\max}\leqslant e_i,f_i
\leqslant\mathrm{VM}_i^{\max}.
\]
Valid bounds on the lifted voltage products are
\[
-\mathrm{VM}_i^{\max}\cdot\mathrm{VM}_j^{\max}
\leqslant c_a,s_a\leqslant
\mathrm{VM}_i^{\max}\cdot\mathrm{VM}_j^{\max},
\qquad a=(i,j)\in\mathcal{E}_{\mathrm{br}}.
\]

\paragraph{Branch thermal limits.}
The apparent power at each branch end is restricted
by its thermal rating $\overline S_a$:
\[
\begin{aligned}
(p_a^f)^2+(q_a^f)^2&\leqslant\overline S_a^2,\\
(p_a^t)^2+(q_a^t)^2&\leqslant\overline S_a^2.
\end{aligned}
\]

\paragraph{Jabr inequalities.}
The formulation additionally includes the rotated-cone
quadratic inequalities
\[
c_a^2+s_a^2
\leqslant \mathrm{VMsq}_i\cdot\mathrm{VMsq}_j,
\qquad a=(i,j)\in\mathcal{E}_{\mathrm{br}}.
\]

\paragraph{Voltage angle difference limits.}
For prescribed angle difference bounds
$-\pi/2<\underline\delta_a\leqslant\overline\delta_a<\pi/2$,
the constraint
\[
\underline\delta_a\leqslant\theta_i-\theta_j
\leqslant\overline\delta_a
\]
is represented using the lifted voltage products as
\[
\tan(\underline\delta_a)\cdot c_a\leqslant s_a
\leqslant\tan(\overline\delta_a)\cdot c_a,
\]
with the variable bound $c_a\geqslant0$.
The resulting two inequalities per branch are affine.

\paragraph{Reference bus.}
Rotational symmetry is removed by fixing the voltage
angle at a reference bus $i_{\mathrm{ref}}$:
\[
f_{i_{\mathrm{ref}}}=0,\qquad e_{i_{\mathrm{ref}}}\geqslant0.
\]
The fixed component $f_{i_{\mathrm{ref}}}$ is substituted
before constructing the QCQP, and the nonnegativity of
$e_{i_{\mathrm{ref}}}$ is imposed as a variable bound.

\subsection{Objective and QCQP Structure}

For quadratic generation costs, the ACOPF objective is
\begin{equation}
\label{eq:acopf-objective}
\min\quad\sum_{g\in\mathcal{G}_{\mathrm{gen}}}
\left(\alpha_g\cdot p_g^2+\beta_g\cdot p_g+\gamma_g\right),
\end{equation}
where $\alpha_g$, $\beta_g$, and $\gamma_g$ are the
generation cost coefficients.

The resulting formulation consists of a quadratic objective,
affine constraints, convex quadratic inequalities, and
nonconvex quadratic equalities. Its nonconvexity arises from
the exact voltage and power-flow relationships.

By collecting the generation, rectangular voltage, lifted
voltage-product, bus-injection, and branch-flow variables
into a decision vector $x$, the formulation can be expressed
in the QCQP form of Equation~\eqref{eq:qcqp}.
The model dimensions reported in Section~\ref{sec:acopf}
count each scalar equality once and exclude variable bounds.
LAP is applied directly to this QCQP representation,
constructing sparse variable-domain partitions to strengthen
its initial relaxation while preserving the original
ACOPF feasible set.

\FloatBarrier
\newpage
\end{document}